\documentclass[times, twoside]{zHenriquesLab-StyleBioRxiv}
\usepackage{multirow}
\usepackage{booktabs}
\usepackage{needspace}
\usepackage{xurl}

\providecommand{\doi}[1]{\href{https://doi.org/#1}{doi:#1}}
\leadauthor{Zhang}

\begin{document}

\title{Continual evolution of TCR--pMHC binding prediction with a multi-agent virtual dry--wet loop}
\shorttitle{Agentic-TPH}

\author[1,3,\dag]{Yuyan Zhang}
\author[2,\dag]{Yiling Zhou}
\author[4,5]{Xinyuan Zhu}
\author[1,3]{Jiadong Lu}
\author[1,*]{Xinting Hu}
\author[1,*]{Fuli Feng}

\affil[1]{School of Artificial Intelligence and Data Science, University of Science and Technology of China, Hefei 230026, China.}
\affil[2]{School of Information Science and Technology, University of Science and Technology of China, Hefei 230026, China.}
\affil[3]{Zhongguancun Academy, Beijing, China.}
\affil[4]{Ant Group, Hangzhou, China.}
\affil[5]{College of Computer Science and Technology, Zhejiang University, Hangzhou, China.}

\maketitle

\begingroup
\renewcommand{\thefootnote}{\dag}\footnotetext{These authors contributed equally to this work.}%
\renewcommand{\thefootnote}{*}\footnotetext{Corresponding authors.}%
\endgroup

\subsection*{Abstract}
\begin{abstract}
\noindent Predicting T-cell receptor (TCR) recognition of peptide--major histocompatibility complex (pMHC) targets facilitates antigen discovery, vaccine design and immunotherapy. Progress comes from advances in computational modeling and wet-lab experiments, yet the two communities remain poorly connected, leaving predictors slow to incorporate new experimental data and predictions struggling to reach wet-lab researchers. To bridge this divide, we present Agentic-TPH, a multi-agent framework establishing a virtual dry--wet loop across distributed laboratories. Specialized agents continuously curate binding data from new studies, retrain predictors and recommend candidate pMHCs and TCRs to researchers. Agentic-TPH assembled a cross-species paired TCR--pMHC dataset 3.15 times the largest published, achieved relative AUROC gains from continual updates of 13.2\% on an external benchmark and 22\%--29\% on closely related unseen peptides, and reached 44.3\% mean top-100 target recall on researchers' subsequent studies. By continually linking predictor development and wet-lab research, Agentic-TPH supports community-scale TCR--pMHC discovery.
\end{abstract}

\begin{corrauthor}
\href{mailto:xinting@ustc.edu.cn}{xinting\at ustc.edu.cn}; \href{mailto:fengfl@ustc.edu.cn}{fengfl\at ustc.edu.cn}
\end{corrauthor}
\vspace{2pt}\noindent\textcolor{black!30}{\rule{\linewidth}{0.4pt}}\vspace{4pt}

T cells recognize short peptides presented by major histocompatibility complex (MHC) molecules through T-cell receptors (TCRs), mediating antigen-specific immunity against infection and cancer. Predicting which TCR binds a given peptide--MHC (pMHC) complex across polymorphic MHC alleles, diverse peptides and expansive TCR repertoires is fundamental to antigen discovery, vaccine design and T-cell immunotherapy\cite{sewell2012,hudson2023}. Computational researchers have developed deep-learning predictors that learn sequence-based binding patterns from curated TCR--pMHC datasets\cite{nettcr2020,nettcr22,ergo2,pmtnet2021,titan2021,stapler,mixtcrpred}. In parallel, wet-lab immunologists use high-throughput sequencing, single-cell assays and functional screens to produce new binding measurements that are published and gradually enter public databases such as IEDB and VDJdb\cite{iedb,vdjdb}. In principle, computational modeling and experimental immunology should reinforce each other in a continual dry--wet loop, with emerging measurements expanding training coverage and updated models guiding subsequent experimental discovery.

\begin{figure*}[tp]
\centering
\includegraphics[width=\textwidth,height=0.69\textheight,keepaspectratio]{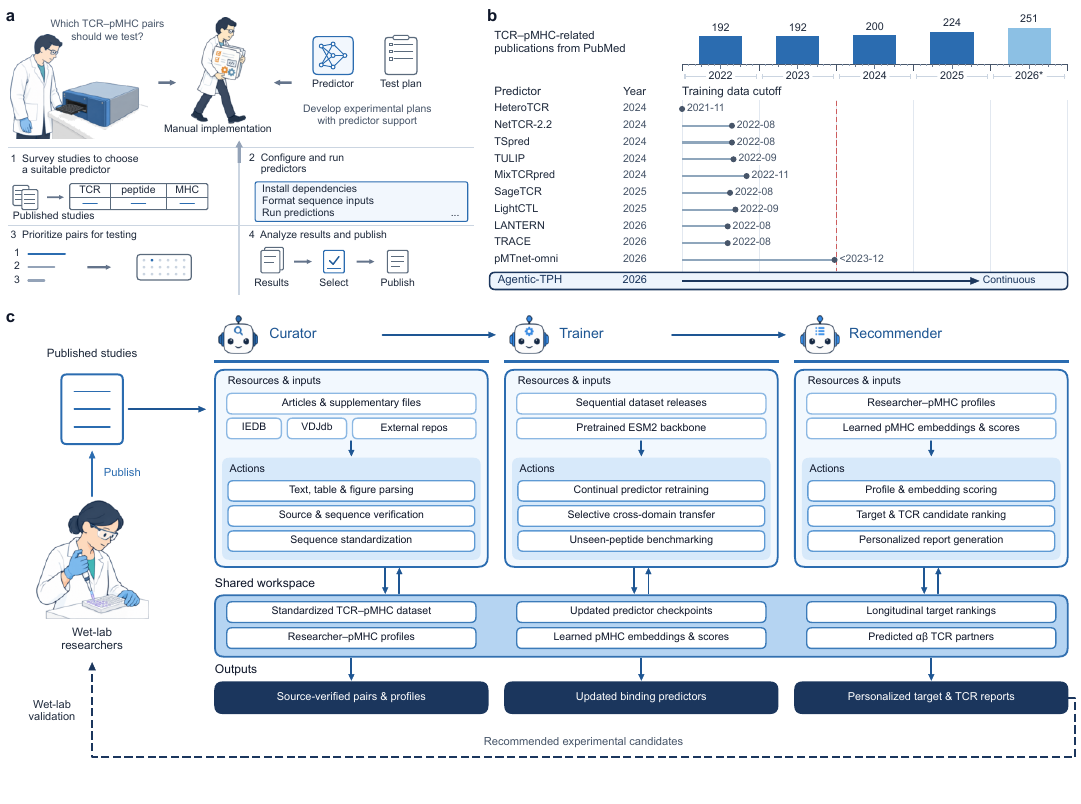}
\caption{\textbf{Agentic-TPH connects TCR--pMHC binding data, predictors and researchers.} \textbf{a}, Manual workflow by which researchers apply computational predictors in experimental planning: surveying studies to select a predictor, preparing inputs to run predictions, prioritizing candidate TCR--pMHC pairs for testing and analyzing results for publication. \textbf{b}, Annual TCR--pMHC publications in PubMed, with $2026^{\ast}$ counted through 17 November 2026 (top), and training-data cutoffs of 10 recent predictors compared with Agentic-TPH (bottom). The vertical dashed line marks 1 January 2024 (PubMed query and predictor references in Source Data). \textbf{c}, Architecture of the three-agent virtual dry--wet loop. Curator collects positive TCR--pMHC binding pairs and researcher--pMHC profiles from public databases, published articles and external repositories; Trainer updates binding predictors across sequential dataset releases; and Recommender combines researcher profiles with learned pMHC embeddings and binding scores to generate personalized reports. The dashed arrow indicates recommendations delivered to stimulate subsequent wet-lab experiments.}

\label{fig:overview}
\end{figure*}

In practice, these two communities remain largely disconnected, breaking the dry--wet loop at both ends. On the experimental side, generic published predictors rarely match a laboratory's specific MHC alleles, host species or disease focus, requiring substantial manual selection and interpretation before predictions can inform bench work (Fig.~\ref{fig:overview}a). On the computational side, existing predictors remain fixed on historical training sets while newly measured binding pairs accumulate across scattered papers, supplementary tables and external repositories long before entering curated databases (Fig.~\ref{fig:overview}b). This disconnection leaves training data skewed toward well-studied human leukocyte antigen (HLA) class I epitopes and, together with heterogeneous historical assays\cite{messemaker2026}, limits generalization to emerging antigens, MHC class II molecules and preclinical animal models. Overcoming this bottleneck requires shifting from static models and datasets to a continual cycle that links ongoing experimental literature directly with model updates and laboratory-specific discovery.

Here we present Agentic-TPH, a multi-agent framework that establishes a community-scale virtual dry--wet loop linking published experimental immunology with continual computational prediction (Fig.~\ref{fig:overview}c). Three specialized agents, Curator, Trainer and Recommender, convert ongoing literature into updated binding datasets, retrained cross-species predictors and personalized target recommendations. Operating this loop across the immunology literature, we show that automated curation expands paired cross-species TCR--pMHC data more than threefold with high extraction accuracy, enabling continual retraining to outperform nine published static predictors. Across underrepresented MHC classes and animal models, we find that simply pooling all data often degrades accuracy, whereas matching datasets by MHC class or host species improves cross-domain transfer. 
Finally, we show that combining researcher publication histories with continually updated pMHC representations anticipates investigators' subsequent experimental targets, pairing each target with candidate $\alpha\beta$ TCRs and supporting references.
Agentic-TPH thus turns ongoing wet-lab literature directly into continual model improvement and targeted experimental guidance. By closing the dry--wet loop across a distributed research community, it moves TCR--pMHC modeling beyond static predictors and outlines a general framework for biological AI that co-evolves with experimental discovery.

\subsection*{Overview of Agentic-TPH}
Agentic-TPH is a multi-agent framework that turns newly published immunology studies into updated binding predictors and candidate targets for experimental testing (Fig.~\ref{fig:overview}c). Operating around a shared workspace, three specialized agents divide the discovery cycle: Curator extracts reported TCR--pMHC binding pairs alongside researcher--pMHC publication histories across human and non-human MHC classes I and II; Trainer retrains binding predictors on each curated release to produce updated interaction scores and pMHC sequence representations; and Recommender integrates these evolving representations with each investigator's publication history to nominate novel pMHC targets and top-ranked paired $\alpha\beta$ TCRs with supporting references.

\subsection*{Scaling TCR--pMHC data curation}
\begin{figure*}[tp]
\centering
\includegraphics[width=\textwidth,height=0.69\textheight,keepaspectratio]{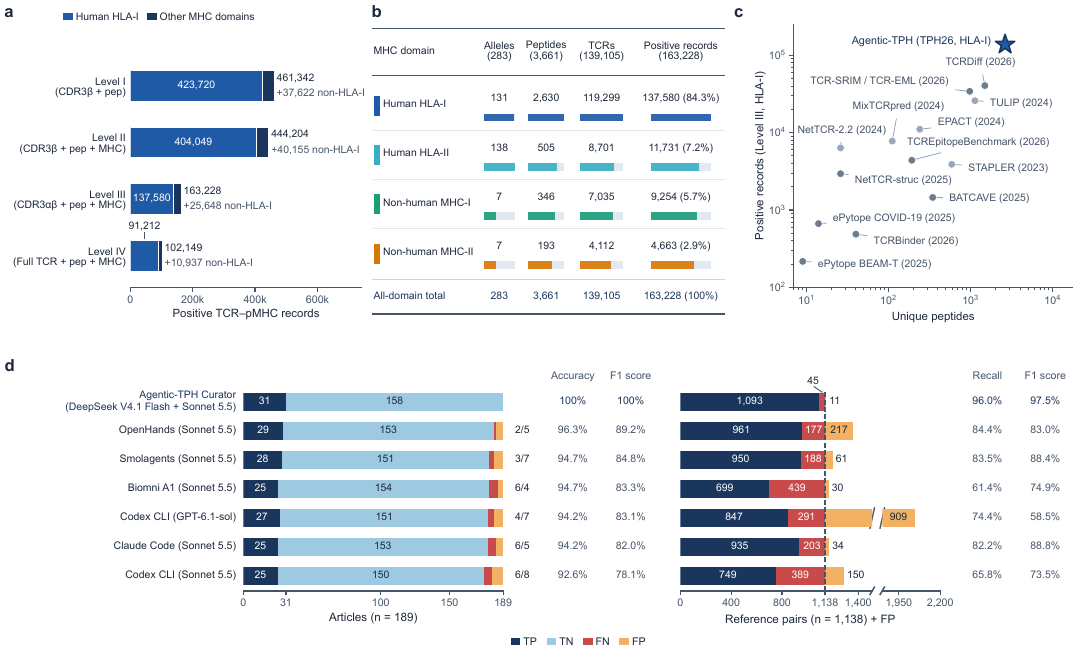}
\caption{\textbf{TPH26 dataset scale, MHC domain coverage, external comparison and curation accuracy.} \textbf{a}, Positive TCR--pMHC binding records across sequence-completeness Levels I--IV in the June 2026 Agentic-TPH release (TPH26), split into human HLA class I and other MHC domains (deduplicated by peptide and CDR3$\beta$ at Level~I and with MHC allele from Level~II onward). \textbf{b}, Level~III composition across the four MHC domains, spanning 283 MHC alleles, 3,661 unique peptides (domain counts sum to 3,674 across 12 cross-domain shared peptides, including one across three domains), 139,105 paired $\alpha\beta$ TCRs (domain counts sum to 139,147 across 42 cross-domain shared TCRs) and 163,228 positive records. Horizontal bar lengths are scaled as $\log_{10} x / \log_{10} x_{\max}$ relative to each column maximum. \textbf{c}, Uniform Level~III comparison of Agentic-TPH (TPH26, human HLA class I) with 13 human HLA class I datasets by unique peptides and positive records on logarithmic axes. \textbf{d}, April--June 2026 curation benchmark across $n = 189$ pre-screened articles (31 positive and 158 negative studies; left) and $n = 1{,}138$ expert-annotated positive reference pairs (right; broken horizontal axis at $1{,}400\,//\,1{,}950$), comparing Agentic-TPH Curator with six baseline configurations across five coding and biomedical agent systems by true positives (TP), true negatives (TN), false negatives (FN) and false positives (FP; listed as FN/FP next to baseline bars at left).}
\label{fig:curator}
\end{figure*}

Curator integrates public databases, external repositories and published articles with supplementary files to extract positive TCR--pMHC binding records with assay readouts, binding outcomes and publication sources, alongside researcher--pMHC publication profiles (Extended Data Fig.~1). Following the four-level completeness hierarchy of Hi-TPH\cite{hitph}, records progress from single-chain peptide and $\beta$-chain complementarity-determining region 3 (CDR3$\beta$) pairs at Level~I and MHC-resolved single-chain pairs at Level~II to paired CDR3$\alpha\beta$ sequences at Level~III and full TCR sequences at Level~IV, the two levels used for binding modeling (Methods). Using this pipeline, Curator assembled the June 2026 release TPH26, comprising 461,342 positive records at Level~I and 163,228 paired $\alpha\beta$ records at Level~III across 283 MHC alleles, 3,661 unique peptides and 139,105 $\alpha\beta$ TCRs (Fig.~\ref{fig:curator}a,b). Beyond human HLA class I, TPH26 spans all four MHC domains, adding 25,648 Level~III records across human HLA class II and non-human MHC classes I and II. On the paired-chain Level~III standard, TPH26 reaches 3.15-fold the total size of the largest published training dataset, TCRDiff\cite{tcrdiff2026}, and ranks first among 14 datasets in both human HLA class I records and unique peptides\cite{tcrdiff2026,tcrsr2026,tcreml2026,tulip2024,epact2024,mixtcrpred,nettcr22,nmeth_tcr_benchmark,stapler,nettcrstruc2025,batcave2025,epytopetcr2025,tcrbinder2026} (Fig.~\ref{fig:curator}c and Supplementary Table~1). Dataset expansion therefore reflects broader peptide, MHC allele and species coverage rather than repeated sampling of heavily studied human HLA class I epitopes.

To test whether automated curation maintains high precision on newly published literature, we benchmarked Curator on 189 pre-screened immunology articles published between April and June 2026, comprising 31 studies with experimentally confirmed binding pairs and 158 negative studies (Methods). Curator classified all 189 articles without error and recovered 96.0\% of the 1,138 expert-annotated reference pairs with a pair F1 score of 97.5\%, keeping false positives to 11 pairs across the entire set (Fig.~\ref{fig:curator}d and Extended Data Table~1). By contrast, six general-purpose coding and biomedical agent baselines\cite{openhands2025,smolagents2025,biomni2026} misclassified 7 to 14 articles and missed 177 to 439 reference pairs while introducing 30 to 909 false positives. Error inspection identified two main failure modes in these general-purpose agents: omissions occurred when paired TCR chains were split across figures and multi-sheet tables or when long workflows failed mid-run, whereas false positives arose from mistaking peptide-pool screens, bulk repertoire tables or non-binding controls for confirmed TCR--pMHC pairs. Curator sharply reduces both error types, showing that automated literature curation can expand TCR--pMHC datasets reliably at publication scale.

\subsection*{Continual updates improve binding prediction}
\begin{figure*}[tp]
\centering
\includegraphics[width=\textwidth,height=0.85\textheight,keepaspectratio]{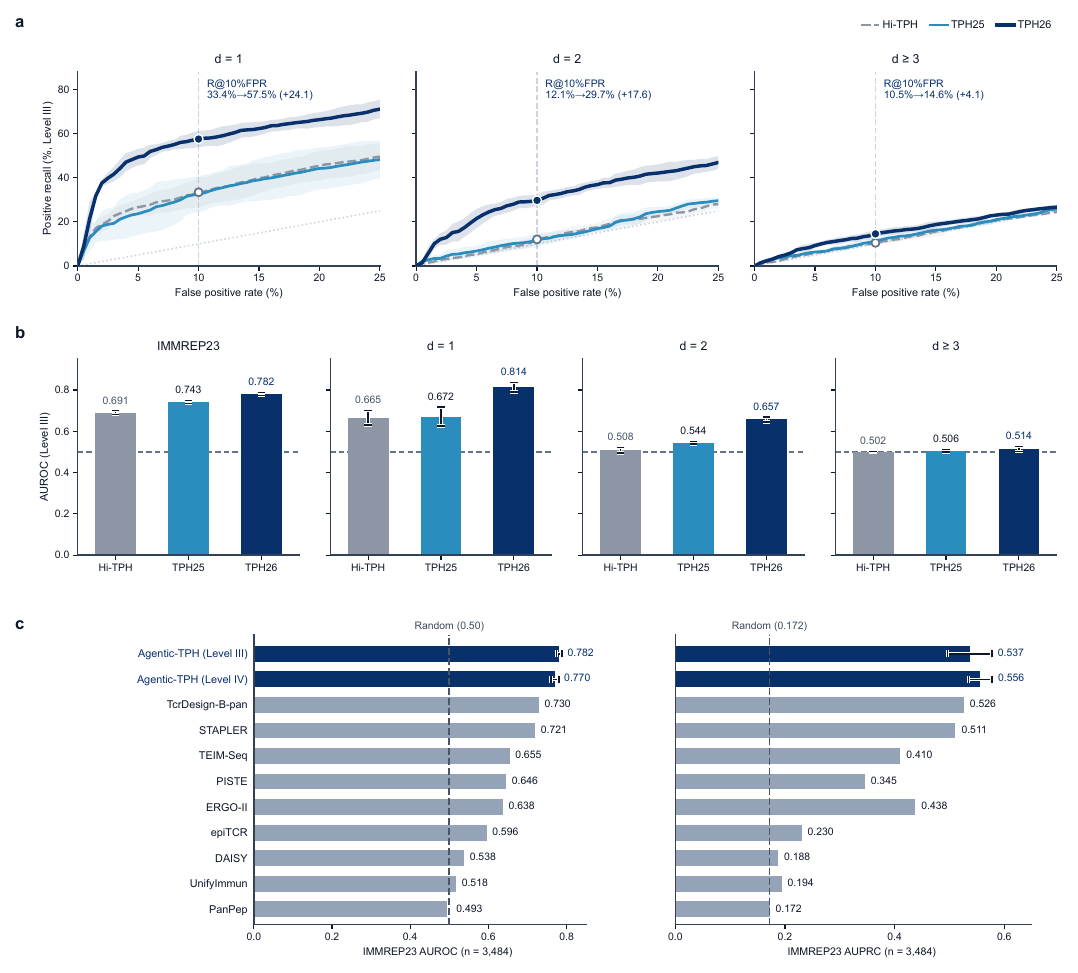}
\caption{\textbf{Continual dataset expansion improves TCR--pMHC binding prediction.} \textbf{a}, Low false-positive-rate (0--25\%) positive recall curves for Level~III predictors trained on chronological human HLA class I releases (Hi-TPH, TPH25 and TPH26) across unseen-peptide edit-distance sets ($d = 1$, $n = 1{,}556$; $d = 2$, $n = 874$; $d \ge 3$, $n = 1{,}402$). Callouts show Recall@10\%FPR (with percentage-point gains from Hi-TPH to TPH26) and dotted diagonals mark chance. \textbf{b}, Mean AUROC across releases on IMMREP23 ($n = 3{,}484$) and the three unseen-peptide distance sets. Horizontal dashed lines mark chance (0.50); multi-source ablations and parallel full-TCR Level~IV scaling appear in Extended Data Fig.~2a,d. \textbf{c}, IMMREP23 AUROC (left; vertical dashed line marks chance, 0.50) and AUPRC (right; vertical dashed line marks positive prevalence, 0.172) comparing TPH26-trained Agentic-TPH Level~III and Level~IV predictors with nine published predictors ($n = 3{,}484$; epiTCR, $n = 3{,}457$; TEIM-Seq, $n = 3{,}463$). Shaded bands and error bars show mean $\pm$ s.d.\ across $n = 3$ training seeds in \textbf{a}, \textbf{b} and for Agentic-TPH in \textbf{c}; the nine published baselines were evaluated directly from their official released checkpoints.}
\label{fig:increment}
\end{figure*}

To determine how continual dataset expansion shapes binding generalization, we trained Level~III and Level~IV predictors using Trainer's fixed ESM2-based architecture\cite{esm2} on three chronological human HLA class I releases: Hi-TPH\cite{hitph} from April 2024, TPH25 from June 2025 and TPH26 from June 2026. After excluding test pairs prior to training, we benchmarked each release on the external IMMREP23 dataset\cite{immrep23} and on unseen-peptide sets at minimum Levenshtein edit distances $d = 1$, $d = 2$ and $d \ge 3$ to training peptides, using within-MHC 1:1 degree-balanced negative pairing to eliminate cross-allele and receptor-frequency shortcuts\cite{dens2023,immrep23,mixtcrpred} (Methods and Extended Data Fig.~2c). Across IMMREP23 and near-neighbor unseen epitopes, successive releases drove steady gains, raising Level~III area under the receiver operating characteristic curve (AUROC) from 0.691 to 0.782 on IMMREP23, from 0.665 to 0.814 at $d = 1$ and from 0.508 to 0.657 at $d = 2$, with parallel improvements for full-TCR Level~IV predictors (Fig.~\ref{fig:increment}b, Extended Data Fig.~2d and Supplementary Table~2). At a 10\% false-positive rate, Level~III positive recall correspondingly increased from 33.4\% to 57.5\% at $d = 1$ and from 12.1\% to 29.7\% at $d = 2$ (Fig.~\ref{fig:increment}a). By contrast, at $d \ge 3$, balanced-negative AUROC remained near chance across all releases. Minimum edit-distance distributions explain this divergence: from Hi-TPH to TPH26, the mean minimum distance to training peptides dropped from 2.1 to 1.0 on IMMREP23, from 1.3 to 1.0 at $d = 1$ and from 3.2 to 2.0 at $d = 2$, whereas peptides at $d \ge 3$ and in the prospective IMMREP25 benchmark\cite{immrep25} stayed distant at $\bar{d} \ge 4.4$ across both releases, leaving IMMREP25 near chance (Extended Data Fig.~2b). Moreover, near-neighbor performance at $d = 1$ and $d = 2$ reflects both local peptide similarity and cross-reactive TCRs shared with training peptides, with accuracy decreasing on receptor-disjoint subsets (Supplementary Table~3). Continual data growth thus extends generalization by populating local sequence neighborhoods around known epitopes, whereas receptor-disjoint unseen epitopes and distant peptides remain challenging for sequence-only retraining.

Comparing data sources within TPH26 further showed why multi-source curation outperforms database-only training: despite contributing the smallest sample count, the published-article subset outperformed the nearly sevenfold larger public-database subset across IMMREP23 and near-neighbor unseen peptides and ranked first on both benchmarks under equal-sample matching at 15,742 pairs, pointing to higher per-sample generalization value from recent literature (Extended Data Fig.~2a). Combining all three sources substantially improved accuracy over public-database training while maximizing peptide and MHC coverage. On IMMREP23, both TPH26 predictors surpassed all nine TCR--pMHC predictors\cite{panpep2023,unifyimmun2024,daisy2025,epitcr2023,teim2023,piste2024,ergo2,stapler,tcrdesign2026}, with Level~III achieving the highest AUROC via broader epitope coverage and Level~IV achieving the highest area under the precision--recall curve (AUPRC) of 0.556 via full TCR context (Fig.~\ref{fig:increment}c and Supplementary Table~3). Continual multi-source curation thus allows a single fixed architecture to surpass diverse models trained on static datasets.

\subsection*{Transfer across MHC classes and species}
\begin{figure*}[tp]
\centering
\includegraphics[width=\textwidth,height=0.76\textheight,keepaspectratio]{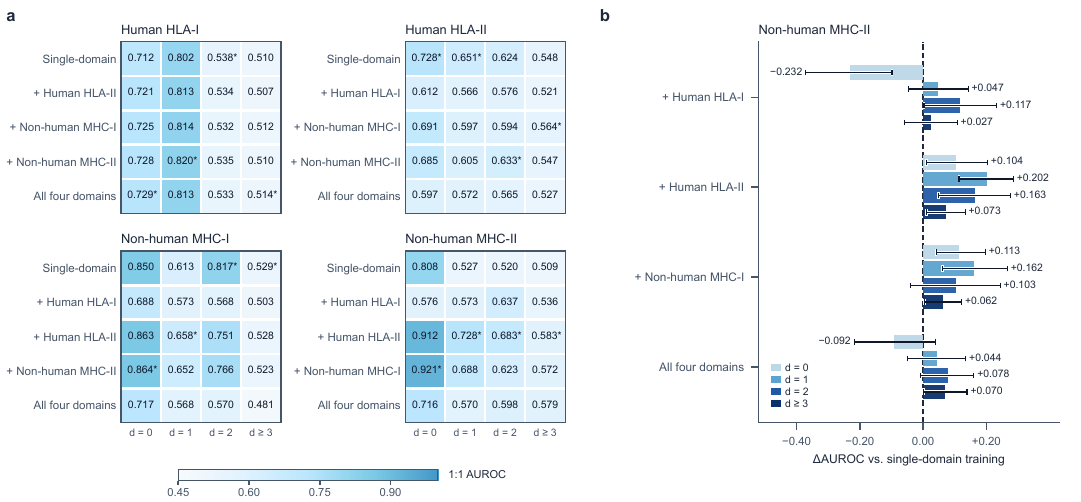}
\caption{\textbf{Transfer varies across MHC classes and host species.} \textbf{a}, In-domain test AUROC across five Level~III training compositions for each target MHC domain under within-MHC 1:1 degree-balanced negative pairing. Benchmarks span test pairs sharing training peptides ($d = 0$; $n = 3{,}214$, $354$, $294$ and $46$ across human HLA class I, human HLA class II, non-human MHC class I and non-human MHC class II) and unseen-peptide sets at $d = 1$ ($n = 690$, $246$, $104$ and $76$), $d = 2$ ($n = 434$, $188$, $36$ and $34$) and $d \ge 3$ ($n = 1{,}520$, $578$, $222$ and $114$). Cell values show mean AUROC across $n = 3$ training seeds, and asterisks mark the highest mean AUROC in each column (across-seed s.d.\ and stratified test-set bootstrap 95\% confidence intervals for non-human MHC class II, $n = 34$--$114$, are provided in Source Data). \textbf{b}, Change in mean AUROC ($\Delta$AUROC) on non-human MHC class II relative to single-domain training when jointly trained with human HLA class I, human HLA class II, non-human MHC class I or all four domains across $d = 0$, $d = 1$, $d = 2$ and $d \ge 3$. Bars and error bars show three-seed mean differences and paired test-set bootstrap 95\% confidence intervals, and the vertical dashed line marks $0.00$.}
\label{fig:panmhc}
\end{figure*}

Predicting TCR--pMHC binding in human CD4$^{+}$ T-cell immunity and preclinical animal models requires modeling human HLA class II and non-human MHC classes I and II, where available binding records remain scarce compared with human HLA class I. TPH26's four-domain coverage allows us to test systematically how training data from one MHC class or species affect prediction in another. To establish practical transfer rules for scarce domains, we compared single-domain, pairwise and four-domain training compositions for each target domain on test TCR--pMHC pairs sharing training peptides at $d = 0$ and unseen peptides at edit distances $d = 1$, $d = 2$ and $d \ge 3$ under within-MHC 1:1 degree-balanced negative pairing (Fig.~\ref{fig:panmhc}a and Extended Data Table~2).

These cross-domain experiments revealed two principles for modeling scarce MHC domains: pooling more training data across domains does not guarantee better accuracy, and strong transfer occurs most clearly between biologically compatible domains without severe scale imbalance. Data-rich human HLA class I and moderately sized human HLA class II performed best or near-best under single-domain training, whereas pooling scarce domains with the human HLA class I dataset, which is more than an order of magnitude larger, was associated with poorer minority-domain performance. In human HLA class II and non-human MHC class I, adding human HLA class I or pooling all four domains reduced accuracy across both $d = 0$ and unseen-peptide benchmarks. In the smallest domain, non-human MHC class II, adding human HLA class I or pooling all four domains caused the sharpest drop at $d = 0$, lowering AUROC from 0.808 to 0.576 and 0.716, respectively, even though unseen-peptide AUROC rose by 0.027 to 0.117 from its near-chance single-domain baseline. By contrast, selectively pairing non-human MHC class II with class-matched human HLA class II or species-matched non-human MHC class I improved prediction across all edit distances, raising AUROC to 0.912 and 0.921 at $d = 0$, from 0.527 to 0.728 and 0.688 at $d = 1$, from 0.520 to 0.683 and 0.623 at $d = 2$, and from 0.509 to 0.583 and 0.572 at $d \ge 3$ (Fig.~\ref{fig:panmhc}a,b). Selective gains also appeared in non-human MHC class I at $d = 0$ and $d = 1$ when paired with non-human MHC class II or human HLA class II, and in human HLA class II at $d = 2$ when paired with non-human MHC class II.

Peptide-length, MHC pseudosequence and TCR sequence comparisons, together with relative dataset size, help explain these transfer patterns. Class-matched human and non-human MHC class II molecules share open peptide-binding grooves that accommodate longer peptides, with median lengths of 15 and 13 amino acids compared with 9 and 8 for class I (Extended Data Fig.~3a), and retain 30.6\% mean sequence identity across homologous binding-groove positions, whereas class I and class II 34-residue input pseudosequences share only 6.9\% to 10.4\% positional overlap across their distinct chain encodings (Extended Data Fig.~3b). Conversely, although human and non-human MHC class I alleles share 46.0\% binding-groove identity, the 15-fold larger human HLA class I corpus overwhelms minority non-human alleles during joint training, whereas comparably sized domains avoid majority-domain dominance. Meanwhile, species-matched non-human class I and class II datasets, which are predominantly murine, draw from shared host TCR variable-gene repertoires and preserve high CDR3$\alpha\beta$ sequence motif similarity across MHC classes (Extended Data Fig.~3c). These findings establish a practical rule for scarce MHC classes and animal models: cross-domain training should pair comparably scaled datasets matched by MHC class or host species.

\subsection*{Personalized target recommendation}
\begin{figure*}[tp]
\centering
\includegraphics[width=\textwidth,height=0.72\textheight,keepaspectratio]{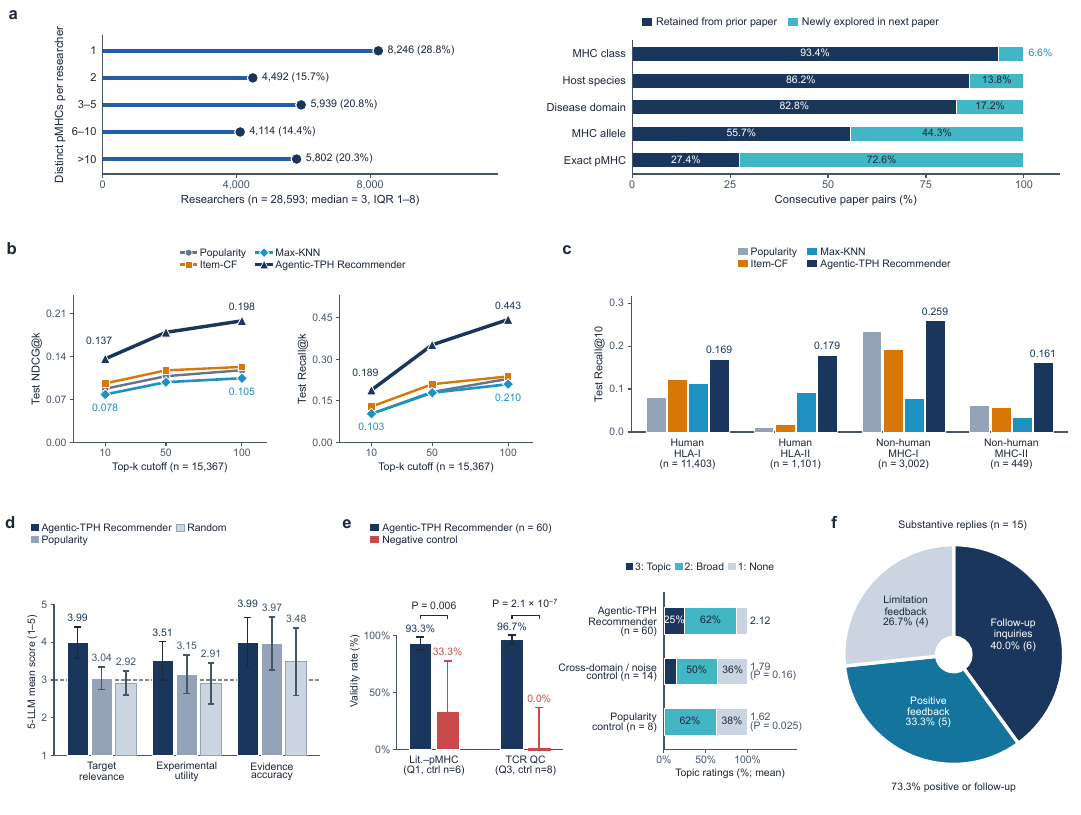}
\caption{\textbf{Longitudinal researcher specialization, personalized pMHC target recommendation and report validation.} \textbf{a}, Distinct curated pMHC targets per researcher ($n = 28{,}593$; median 3, interquartile range 1--8; left) and retention versus new exploration across $n = 7{,}319$ consecutive publication pairs ($n = 6{,}935$ pairs with resolved MHC metadata; right). \textbf{b}, Test normalized discounted cumulative gain ($\text{NDCG}@k$, left) and $\text{Recall}@k$ (right) across $k \in \{10, 50, 100\}$ on the equal-weight three-task average ($n = 15{,}367$ queries over $21{,}051$ pMHCs; three-seed means for Agentic-TPH Recommender; Extended Data Fig.~4d). \textbf{c}, Equal-weight test $\text{Recall}@10$ across human HLA class I ($n = 11{,}403$), human HLA class II ($n = 1{,}101$), non-human MHC class I ($n = 3{,}002$) and non-human MHC class II ($n = 449$). Domain query counts sum to $15{,}955$ across $15{,}367$ queries because $584$ multi-target queries span two ($580$) or three ($4$) MHC domains; per-query recall is scored over all withheld targets of each query and macro-averaged equally across the three tasks. \textbf{d}, Five-LLM blinded evaluation across $n = 60$ researcher triplets ($900$ evaluations; bars and error bars show mean $\pm$ s.d.\ across the five LLM judge-family means on a 1--5 scale; dashed line, 3.0; Extended Data Fig.~5c). \textbf{e}, Double-blind human evaluation across $N = 45$ cases ($90$ evaluations by two immunology researchers). Left, validity rates for literature--pMHC attribution (Q1) and TCR plausibility (Q3) comparing Agentic-TPH Recommender ($n = 60$ ratings; 95\% cluster-bootstrap confidence intervals) with reference-noise ($n = 6$) and invalid-TCR ($n = 8$; Clopper--Pearson 95\% intervals) negative controls (two-sided Fisher's exact tests across disjoint cases: $35/39$ versus $2/6$, $P = 0.006$, and $35/37$ versus $0/8$, $P = 2.1 \times 10^{-7}$). Right, topic-alignment scores (Q2, 1--3 scale; means at right) comparing Agentic-TPH Recommender ($n = 60$) with cross-domain or reference-noise ($n = 14$: $8$ cross-domain and $6$ reference-noise; $P = 0.16$) and popularity ($n = 8$; $P = 0.025$) controls (two-sided Mann--Whitney $U$ tests across disjoint cases). \textbf{f}, De-identified substantive replies from recipient researchers ($n = 15$ across $798$ emailed reports) across follow-up inquiries, positive feedback and limitation feedback.}
\label{fig:recommendation}
\end{figure*}

Closing the loop to wet-lab investigators requires prioritizing candidate pMHC targets and TCRs matched to each laboratory's experimental system. From 3,125 immunology studies published between January 2010 and June 2026, Curator assembled longitudinal profiles across 28,593 investigators and 21,051 sequence-resolved pMHC targets, revealing strong laboratory specialization alongside continual epitope exploration. Individual investigators studied a median of three targets, reflecting limited per-investigator histories. Across consecutive publication pairs, laboratories conserved MHC class in 93.4\% of transitions, host species in 86.2\%, disease domain in 82.8\% and MHC alleles in 55.7\%, yet moved to previously unstudied pMHC targets in 72.6\% of next publications (Fig.~\ref{fig:recommendation}a). Recommending globally popular targets therefore ignores laboratory-specific MHC and disease constraints, whereas relying on prior targets or co-occurrence alone misses most newly explored epitopes. These patterns motivate Agentic-TPH's two-step workflow of prioritizing personalized pMHC targets before ranking candidate $\alpha\beta$ TCRs.

To test whether Recommender anticipates targets studied by active laboratories, we evaluated it on 15,367 test queries across single-target, multi-target and final-paper tasks, partitioning disjoint coauthor groups across splits and masking withheld targets across all coauthors' histories (Methods). Combining curated profiles with Trainer's fine-tuned pMHC representations, Recommender was compared with global popularity, collaborative filtering and embedding nearest-neighbor baselines, called Popularity, Item-CF and Max-KNN. Across top-10, top-50 and top-100 cutoffs, Recommender achieved 1.46- to 2.11-fold higher recall than the three baselines and reached 44.3\% mean $\text{Recall}@100$ across the three tasks (Fig.~\ref{fig:recommendation}b, Extended Data Fig.~4a,d and Supplementary Table~4), leading at every cutoff on single- and multi-target tasks and at $k = 50$ and $k = 100$ on final-paper panels. Paired ablations confirmed that both publication history and fine-tuned representations drive this gain: removing history caused the steepest drop, while removing pMHC embeddings or reverting to pretrained ESM2 lowered accuracy, directly linking Trainer's continual updates to downstream recommendation (Extended Data Fig.~4b and Supplementary Table~5). Recommender also maintained the highest recall across all four MHC domains, whereas Popularity and Item-CF dropped sharply on MHC class II and Max-KNN lagged on non-human MHC (Fig.~\ref{fig:recommendation}c and Extended Data Fig.~4c).

Because 95.5\% of the 21,051 studied pMHC targets lack known paired $\alpha\beta$ TCRs (Extended Data Fig.~5a), we selected recently active investigators and used Recommender to pair their prioritized targets with source DOIs and Trainer-ranked $\alpha\beta$ TCRs within the matching MHC domain, generating 798 personalized reports (Supplementary Table~6 and Methods). Across these reports, 89.0\% of target recommendations fell within edit distance $d \le 2$ of training peptides. In blinded evaluations across five large language model (LLM) families, consensus means across all 798 reports exceeded the 3.0 scale midpoint (Extended Data Fig.~5b). Across 60 stratified researchers with paired controls, Recommender outperformed popularity and random baselines in target relevance and experimental utility while matching popularity in evidence accuracy, and the LLM judges flagged 98\% to 100\% of 80 error-injected controls across four factual-error classes (Fig.~\ref{fig:recommendation}d, Extended Data Fig.~5c,d and Supplementary Table~7). In a counterbalanced double-blind review, two immunology researchers confirmed 93.3\% literature--pMHC attribution accuracy and 96.7\% paired-TCR sequence plausibility while flagging reference-noise and invalid-TCR controls, and rated topic alignment significantly higher than in popularity controls (Fig.~\ref{fig:recommendation}e and Extended Data Fig.~5e). Sending these reports to corresponding investigators prompted 15 substantive replies, of which 11 were positive endorsements or follow-up scientific inquiries and four noted current modeling boundaries (Fig.~\ref{fig:recommendation}f). These validations confirm that Recommender provides accurate, relevant target and receptor candidates for experimental planning.

\section*{Discussion}

Biological deep learning has largely followed a static paradigm in which datasets are compiled once, predictors are frozen after publication and models lag behind newly reported epitopes and alleles. Here we present Agentic-TPH, a multi-agent framework that replaces this static workflow with a continual virtual dry--wet loop operating across distributed immunology laboratories. Through a shared workspace, Curator more than tripled paired TCR--pMHC training data across human and non-human MHC classes I and II, Trainer steadily raised binding-prediction accuracy across chronological releases using the same ESM2 backbone to surpass nine published predictors, and Recommender matched investigators with unstudied pMHCs and candidate $\alpha\beta$ TCRs aligned with their prior publications. These results show that continual multi-source data updates under a fixed architecture can outweigh static architectural complexity, extending generalization by adding sequence neighbors at $d = 1$ and $d = 2$ around emerging epitopes. In addition, transfer to scarce MHC classes and preclinical species depends on biological compatibility across shared MHC classes or host TCR repertoires rather than indiscriminate data pooling.

This continually evolving loop addresses a practical bottleneck in translational T-cell immunotherapy\cite{hudson2023}, where the catalog of clinically relevant epitopes and HLA alleles expands continuously. In individualized neoantigen vaccines\cite{ott2017,rojas2023} and engineered TCR-T therapies, tumor sequencing identifies numerous candidate mutant peptides across diverse HLA alleles, while preclinical development relies on non-human MHC models. Static predictors fall behind as new epitopes and alleles enter the literature and often require manual adaptation for each experimental system. By incorporating newly published binding assays through Curator, expanding near-neighbor generalization and compatible cross-MHC transfer through Trainer, and delivering pMHC and TCR candidates linked to primary publications through Recommender, Agentic-TPH keeps prioritization aligned with emerging evidence and can help narrow which candidates warrant bench validation first.

While continual curation drives substantial gains on near-neighbor epitopes, sequence-only models remain near chance when test peptides differ by three or more residues from training epitopes at $d \ge 3$\cite{tchard2022,immrep25}, where sequence similarity alone no longer captures shared three-dimensional contact motifs. Integrating structural TCR--pMHC representations\cite{tcrdock2023,tcrmodel2,nettcrstruc2025} into Trainer offers a direct route to cross this zero-shot barrier, while extending curated labels from binary binding on unmodified peptides to quantitative binding affinity and post-translational modifications will support therapeutic TCR optimization for potency and safety\cite{hitph,pmtnetomni2026}. Pairing this molecular predictor with virtual cell models could further link TCR--pMHC binding to downstream T-cell activation and functional fate. Finally, connecting Agentic-TPH with automated laboratory agents offers a promising path to validate prioritized target--TCR pairs directly at the bench and experimentally resolve ambiguous records in Curator.

More broadly, Agentic-TPH offers a community-scale model for continually evolving scientific AI. Recent AI scientist systems, biomedical agents\cite{boiko2023coscientist,gottweis2026coscientist,ghareeb2026robin,biomni2026} and agentic virtual cell efforts primarily accelerate discovery within a single project or laboratory. By contrast, Agentic-TPH draws on ongoing experimental studies across a research community, keeping shared datasets and predictors updated alongside wet-lab discovery. Opening this loop through an interactive web platform, where laboratories can query curated records, run updated predictors and integrate specialized agents for de novo TCR design, off-target cross-reactivity screening and single-cell repertoire analysis, can turn isolated bench workflows into a shared, continually improving community resource. Beyond T cells, the same Curator--Trainer--Recommender architecture could be adapted to any experimental field where new measurements continuously outpace static models, such as B-cell receptor and antibody--antigen discovery, outlining a general path toward continually evolving AI across experimental biology.

\section*{Methods}

\subsection*{Overview of Agentic-TPH}

Agentic-TPH coordinates three specialized agents, Curator, Trainer and Recommender, by exchanging standardized files through a shared workspace. Curator writes updated TCR--pMHC binding datasets and researcher--pMHC profiles from newly published literature and public databases to the workspace. As curated data accumulate across releases, Trainer retrains the predictors end-to-end from the pretrained backbone, evaluates generalization, and writes updated checkpoints, pMHC embeddings and candidate TCR binding scores to the workspace. Recommender combines these outputs with researcher profiles to rank novel pMHC targets, pair each target with top-ranked $\alpha\beta$ TCRs and draft primary-literature-backed reports for immunology laboratories. Across the pipeline, large language models (LLMs) handle literature reading, task planning and report drafting, whereas Python and PyTorch scripts run public-repository retrieval, sequence validation, model training and candidate ranking.

\subsection*{Data curation with Curator}

Curator converts raw immunology literature and public databases into curated binding datasets and researcher--pMHC profiles through a four-stage workflow.

\textbf{1. Multi-source data consolidation.} Curator continuously queries immune-receptor databases including IEDB\cite{iedb}, VDJdb\cite{vdjdb} and McPAS-TCR\cite{mcpastcr}, bibliographic indices including Europe PMC, OpenAlex, Crossref and Semantic Scholar, and external repositories such as Zenodo, GitHub and GEO. For published and preprint literature, Curator first retrieves candidate articles with boolean keyword queries and merges preprints, corrigenda and journal articles linked to the same work into a single study record prioritizing the peer-reviewed article, after which an LLM pre-screens titles, abstracts and metadata to retain candidate experimental studies for full-text parsing (Supplementary Note~1). Extracted studies reporting pMHC targets with resolved peptide and MHC sequences enter the researcher--pMHC profiles used by Recommender, while studies reporting experimentally confirmed TCR--pMHC binding pairs also enter the training corpus for Trainer.

\textbf{2. Extraction from text, tables and figures.} Because immunology papers scatter TCR chains, peptides, MHC alleles and binding outcomes across text, spreadsheets and figures, rule-based parsers first scan each article and its attachments to locate candidate sequence columns, MHC mentions and figure panels. Next, a text LLM reads the parsed text and tables and calls a vision-language model only when figures or complex layouts require visual inspection. In our evaluations, we used DeepSeek V4.1 Flash as the text model and Claude Sonnet 5.5 as the vision-language model. Finally, to prevent unsupported records, each extracted field must record its exact source location, including the file and row or character span for text and tables, or the page and panel for figures. When TCR $\alpha$ and $\beta$ chains or their assay readouts appear in separate rows or tables, Curator links them only when the original study assigns them to the same named T-cell clonotype or single-cell barcode. Records lacking source locations are discarded, and conflicting records across text and tables are marked for manual review.

\textbf{3. Sequence and MHC standardization.} To align heterogeneous extractions for downstream structuring and sequence modeling, Curator maps each record into a uniform schema storing the peptide sequence, MHC allele name, CDR3$\alpha$ and CDR3$\beta$ sequences, full TCR sequences or species and V/J gene calls when reported, experimental assay readout and source location. Reported peptide and TCR amino-acid sequences are retained verbatim. To represent MHC alleles as amino-acid inputs across human and non-human class I and class II systems, resolved class I alleles and class II $\alpha/\beta$ pairs are mapped to 34-position binding-groove pseudosequences following NetMHCpan 4.1 and NetMHCIIpan 4.0\cite{netmhcpan41} (Supplementary Note~1).

\textbf{4. Data cleaning and dataset structuring.} During post-extraction cleaning, Curator removes records with non-standard amino-acid characters, nucleotide strings or unsplit peptide pools, reconciles quantitative assay readouts against each study's positivity cutoff, and deduplicates identical observations across sources while retaining all source citations. Confirmed positive TCR--pMHC pairs from binding, functional or structural assays form the June 2026 release, TPH26. Following Hi-TPH\cite{hitph}, TPH26 organizes records into four completeness levels, comprising single-chain peptide--CDR3$\beta$ pairs at Level~I, MHC-resolved single-chain pairs at Level~II, paired CDR3$\alpha\beta$--pMHC records at Level~III, and full TCR $\alpha\beta$ variable-domain records validated with ANARCI or reconstructed from explicit species and V/J gene calls at Level~IV. Levels~III and IV supply Trainer after excluding broad serotypes or haplotypes lacking a unique 34-position pseudosequence, such as murine H-2$^\text{b}$. For comparison on an equal footing, external datasets were recounted from primary files under uniform human HLA class I Level~III criteria.

\subsubsection*{Curation benchmarking}
To evaluate Curator's extraction accuracy at both the article and pair levels, we benchmarked it on 189 pre-screened immunology articles published between April and June 2026 outside TPH26 training data, obtained by boolean keyword retrieval followed by LLM metadata pre-screening. Two doctoral researchers independently curated each article across text, attachments and figures to label 31 positive articles containing 1,138 confirmed TCR--pMHC binding pairs and 158 negative articles. We compared Curator with six baseline configurations across five coding and biomedical agent systems, namely OpenHands\cite{openhands2025}, Smolagents\cite{smolagents2025}, Biomni A1\cite{biomni2026} and Claude Code using Claude Sonnet 5.5, together with Codex CLI using GPT-6.1-sol or Claude Sonnet 5.5. Curator and all six baselines ran autonomously in isolated offline per-article containers, receiving read-only access to the same article source bundles and an identical single-turn task prompt (Supplementary Note~1 and Supplementary Table~8). Extracted pairs absent from the initial reference set were blindly verified from primary articles before scoring. Performance was then scored by article-level classification accuracy and F1 score, together with pair-level recall and F1 score.

\subsection*{Binding prediction with Trainer}

\subsubsection*{Dataset splitting and negative pairing}
Prior to splitting, positive records with resolved 34-position MHC pseudosequences are deduplicated by peptide, MHC allele and paired CDR3$\alpha\beta$ at Level~III, or by full TCR $\alpha\beta$ variable domains at Level~IV while retaining distinct CDR1/CDR2 variants. To prevent receptor leakage across terminal-anchor conventions, records sharing the same peptide, normalized MHC identity and core CDR3$\alpha\beta$ sequence stripped of terminal C, F and W residues are grouped as an indivisible unit across all splits and negative exclusions. For each evaluation benchmark, test-set pair groups, or all test peptides for unseen-peptide benchmarks, are excluded from the corpus first; the remaining positives are partitioned 90:10 into training and validation sets, stratified by peptide while keeping each core-CDR3 pair group intact, and the predictor is retrained (Supplementary Note~1). At Level~IV, high-frequency V/J gene combinations are capped at 150 pairs during validation splitting and negative sampling to balance clonal representation.

Because TPH26 contains only positives, training and validation use dynamic 1:1 random TCR mismatching from the training TCR pool outside all known positive core-CDR3 groups, with sensitivity to MHC-matched and degree-balanced training negatives evaluated in Extended Data Fig.~2c. Conversely, to eliminate MHC-mismatch and receptor-familiarity shortcuts from global random TCR swapping\cite{dens2023,immrep23,mixtcrpred}, all internal unseen-peptide and cross-domain test sets use within-MHC 1:1 degree-balanced negative pairing. Within each MHC allele, positive test pairs are re-paired by matching each pMHC with a different test TCR from the same allele outside known positives, preserving the exact appearance count of every pMHC and every TCR across positive and negative test pairs.

\subsubsection*{Predictor architecture and training}
Trainer fine-tunes the pretrained protein language model ESM2-150M\cite{esm2} end-to-end on concatenated TCR, peptide and 34-position MHC pseudosequence inputs, passing the final-layer 640-dimensional CLS representation through a three-layer $256 \rightarrow 64 \rightarrow 2$ multilayer perceptron with ReLU activations, hidden-layer batch normalization and a softmax readout to predict binding probability. Each TCR chain is bounded to 28 residues per CDR3$\alpha$ or CDR3$\beta$ chain at Level~III and 127 residues per full TCR variable domain at Level~IV; peptide inputs are bounded to 13 residues for class-I-only models and 30 residues when MHC class II data are included. Models are trained with cross-entropy loss and the Adam optimizer at a learning rate of $8\times10^{-5}$ in bfloat16 precision with a global batch size of 32 for up to 100 epochs, stopping after four epochs without validation AUROC improvement. Each training condition is repeated across three random seeds, retaining the best validation checkpoint per seed.

\subsubsection*{Human HLA class I comparisons}
Human HLA class I evaluation used five fixed benchmarks, comprising IMMREP23\cite{immrep23} on mainly seen epitopes, the prospective IMMREP25 zero-shot benchmark\cite{immrep25} at $d \ge 3$, and three mutually exclusive unseen-peptide subsets at minimum Levenshtein edit distances $d = 1$, $d = 2$ and $d \ge 3$ from the full TPH26 training set, where the $d = 2$ split withholds both test peptides and their $d = 1$ neighbors from training. On these benchmarks, we trained matched Level~III and Level~IV predictors under a fixed architecture across Hi-TPH\cite{hitph} from April 2024, the June 2025 snapshot TPH25 and TPH26 from June 2026 (Supplementary Table~2).

Further, to compare data sources within TPH26 human HLA class I, Trainer trained separate Level~III predictors on public databases, published articles and external repositories at native sizes and downsampled to 15,742 pairs each, verifying rankings at exact edit distances $d = 1$ and $d = 2$ from each training subset. Finally, we compared TPH26 predictors on IMMREP23 with nine published predictors using their official checkpoints and supported inputs, spanning PanPep\cite{panpep2023}, UnifyImmun\cite{unifyimmun2024}, DAISY\cite{daisy2025}, epiTCR\cite{epitcr2023} and TEIM-Seq\cite{teim2023} at Level~I, PISTE\cite{piste2024} at Level~II, and ERGO-II\cite{ergo2}, STAPLER\cite{stapler} and TcrDesign-B-pan\cite{tcrdesign2026} at Level~IV (Supplementary Table~3).

\subsubsection*{Cross-domain MHC transfer}
To test transfer across scarce MHC classes and species, Level~III records were split into human HLA class I, human HLA class II, non-human MHC class I and non-human MHC class II. Reserving 10\% of pairs on seen peptides at $d = 0$ alongside unseen-peptide subsets at $d = 1$, $d = 2$ and $d \ge 3$ per domain across all four domains prior to training, Trainer evaluated four single-domain, six pairwise and one four-domain pooled training set across three seeds on identical within-MHC 1:1 balanced test sets. Cross-domain sequence compatibility was compared by peptide-length distributions, pairwise amino-acid identity across 34-position MHC pseudosequences and chain-specific 3-mer Jensen--Shannon similarity ($1 - \text{JSD}$) across IMGT 105--117 core CDR3$\alpha\beta$ loops.

\subsection*{Target recommendation with Recommender}

\subsubsection*{Researcher--target graph and agent workflow}
To construct the researcher--target graph, Curator extracted pMHC histories from 3,125 immunology studies published between January 2010 and June 2026, retaining pMHCs directly assayed or analyzed in each study. Author identities were disambiguated across studies using ORCID records, author-bound institutional emails or exact full names with matching department or laboratory and institutional affiliations. This process linked 28,593 profiled investigators to a shared candidate pool of 21,051 pMHC targets with valid peptide sequences and 34-position MHC pseudosequences.

Operating on the shared workspace alongside Curator and Trainer, Recommender is implemented as a tool-calling LLM agent that coordinates Python modules for researcher-profile synthesis, tabular candidate ranking, domain-matched TCR scoring and report generation.

\subsubsection*{Candidate pMHC representation and HGB ranking}
Because 95.5\% of the 21,051 candidate pMHCs lack known paired TCRs, Recommender encodes each candidate pMHC from its concatenated peptide sequence and 34-position MHC pseudosequence, extracting the L2-normalized 640-dimensional CLS embedding from layer 30 of Trainer's frozen four-domain Level~III ESM2-150M encoder. Each query--candidate pair is represented by 38 tabular features covering cosine similarity to visible prior targets, corpus popularity and recency, target co-occurrence and collaboration, researcher history size, candidate MHC class and species, and metadata alignment across MHC class, species, allele, antigen and disease category (Supplementary Note~1 and Supplementary Table~9). Unreported metadata fields are encoded with explicit missing-value indicators, and all popularity, co-occurrence and coauthor statistics are computed from publications visible to each query.

Recommender's ranking module trains a single shared histogram gradient-boosted decision tree (HGB) model with binary log-loss across 9,971 pooled training queries spanning single-target \textit{Last-one}, three-target \textit{Last-three} and final-publication \textit{Last-paper} tasks, weighting each training study equally across tasks and pairing withheld positive targets with uniformly sampled unobserved candidates. Hyperparameters were selected on the validation split by equal-weight three-task normalized discounted cumulative gain at cutoff 10 ($\text{NDCG}@10$) and fitted across three independent random seeds as a three-seed ensemble.

\subsubsection*{Recommendation benchmarking}
Merged study records and coauthors were partitioned into disjoint coauthor groups defined as connected components of the study--coauthor graph, keeping all coauthored studies within the same split. Partitioning yielded the training split, a validation split of 1,451 queries across 139 coauthor groups, and a test split of 15,367 queries across 417 coauthor groups comprising 7,110 \textit{Last-one}, 6,237 \textit{Last-three} and 2,020 \textit{Last-paper} queries. Targets from any withheld publication were masked across all coauthors in the same group, and visible prior targets were excluded from each researcher's candidate pool. Predictions were scored by $\text{NDCG}@k$ and $\text{Recall}@k$ at $k = 10, 50$ and $100$ against 12 baselines spanning global popularity, collaborative filtering, embedding nearest-neighbor, neural set-prediction and discrete-flow\cite{flowcf2025} models tuned on the same validation metric. Component ablations removed researcher history, antigen and disease metadata or pMHC embeddings, or replaced Trainer's layer-30 representations with layer-10 embeddings or pretrained ESM2-150M embeddings prior to binding fine-tuning.

\subsubsection*{Personalized report generation and evaluation}
For outreach and report generation, we selected profiled investigators with resolved author identities, verified author-linked public email addresses and sequence-resolved pMHC records across the four MHC domains, prioritizing researchers with multiple pMHC-linked publications and recent research activity to assemble 798 recipients. For each recipient, the three-seed HGB ensemble selected the top 10 novel pMHCs outside prior targets, recording each target's minimum Levenshtein edit distance to training peptides, and each target was routed by host species and MHC class to Trainer's matching Level~III predictor, using the joint class II predictor for non-human MHC class II, to score domain-specific pools of natural heterodimeric $\alpha\beta$ TCRs filtered of known positives for that pMHC or peptide and mispaired repository records. Retaining the top three distinct clonotypes per target alongside available V/J gene calls and variable-domain sequences from TPH26, Recommender compiled a personalized PDF report and email summary containing an LLM-drafted research summary, per-target rationales, research-association diagrams linking recipient papers to recommended targets and supporting DOIs, an ESM2-150M architecture schematic, and log-scale histograms comparing the top three TCR scores against the domain-matched TCR pool.

All 798 reports were evaluated independently per recipient by five LLM families, GPT-6, Claude Haiku 5.5, DeepSeek V4.1 Flash, GLM-5.3-Flash and Qwen3.8-Flash, totaling 3,990 evaluations on 1--5 scales for evidence accuracy, target relevance and experimental utility. Under the same rubric, two paired controls compared Recommender with Popularity and Random reports across 60 stratified researchers, and tested 80 reports injected with single errors spanning DOI mismatch, prior target claimed as novel, prediction cited as measured, or peptide and MHC mismatch. For human evaluation, two immunology researchers independently scored masked reports across 45 stratified cases covering all four MHC domains in a counterbalanced double-blind interface, comprising 15 shared reports rated by both reviewers for inter-rater agreement and 30 paired cases against species- and MHC-matched negative controls substituting globally popular epitopes, cross-disease epitopes, misparsed literature records or invalid TCR sequences (Supplementary Note~1 and Supplementary Table~10). Reviewers scored binary literature--pMHC attribution as Q1, 1--3 ordinal topic alignment as Q2 and binary paired TCR plausibility as Q3. Finally, after emailing the 798 personalized reports to the corresponding investigators and collecting replies through 27 November 2026, substantive responses were de-identified and classified into follow-up inquiries, positive feedback or limitation feedback.

\subsection*{Statistics and reproducibility}

No statistical methods were used to predetermine sample sizes; all eligible curated records, curation benchmark articles and test queries were analyzed. Binding-prediction AUROC, AUPRC and low-FPR positive recall are summarized as arithmetic mean $\pm$ s.d.\ across $n = 3$ training seeds. Recommendation $\text{NDCG}@k$ and $\text{Recall}@k$ at $k = 10, 50$ and $100$ were computed independently per random seed, averaged across the three seeds and macro-averaged with equal weights across the three evaluation tasks.

All statistical tests were two-sided. Depending on sample structure and size, 95\% confidence intervals were estimated by cluster-level bootstrap resampling, normal approximation or exact Clopper--Pearson intervals as specified in the corresponding figure and table legends. In the double-blind human evaluation, Recommender and negative-control groups were compared across disjoint cases using Fisher's exact tests for binary ratings and Mann--Whitney $U$ tests for ordinal ratings, and inter-rater reliability across shared cases was quantified with Gwet's $\text{AC}_1$ and quadratic-weighted $\text{AC}_2$\cite{gwet2008} (Supplementary Table~7). Verification of unindexed curation extractions and all LLM and human report evaluations were conducted blind to system or condition identity.

\subsection*{Ethics oversight}

This study analyzed publicly available literature, open immune-receptor databases, computational benchmarks and academic correspondence with published authors through publicly listed institutional email addresses, with spontaneous scholarly replies summarized only as de-identified aggregate counts. Institutional review board approval was therefore not required.

\subsection*{Data availability}

Public immune-receptor databases and external benchmarks used in this study were obtained from IEDB\cite{iedb}, VDJdb\cite{vdjdb}, McPAS-TCR\cite{mcpastcr}, Hi-TPH\cite{hitph}, IMMREP23\cite{immrep23} and IMMREP25\cite{immrep25}. Curated Agentic-TPH datasets and benchmark splits are available at \url{https://huggingface.co/datasets/AI4Immu/Agentic-TPH}, and trained predictor checkpoints are available at \url{https://huggingface.co/AI4Immu/Agentic-TPH}.

\subsection*{Code availability}

Source code for Agentic-TPH is available at \url{https://github.com/Yuyanzh04/Agentic-TPH} under the Apache-2.0 license.

\subsection*{Acknowledgements}

This work was supported by the Key Science \& Technology Project of Anhui Province (202523n10050009).

\subsection*{Author contributions}

F.F. conceived the study and acquired funding. Y. Zhou designed and implemented the initial codebase and benchmarking pipelines. Y. Zhang refined the software, designed and conducted the experiments, analyzed the data and wrote the manuscript. X.Z. and J.L. contributed to methodological and data-curation design. J.L., X.H. and F.F. reviewed and revised the manuscript, and X.H. and F.F. jointly supervised the project.

\subsection*{Competing interests}

The authors declare no competing interests.

\section*{References}
\bibliography{main}

\clearpage
\onecolumn
\section*{Extended Data}

\vspace{4pt}
\noindent
\begin{minipage}{\textwidth}
{\centering\includegraphics[width=\textwidth,height=0.80\textheight,keepaspectratio]{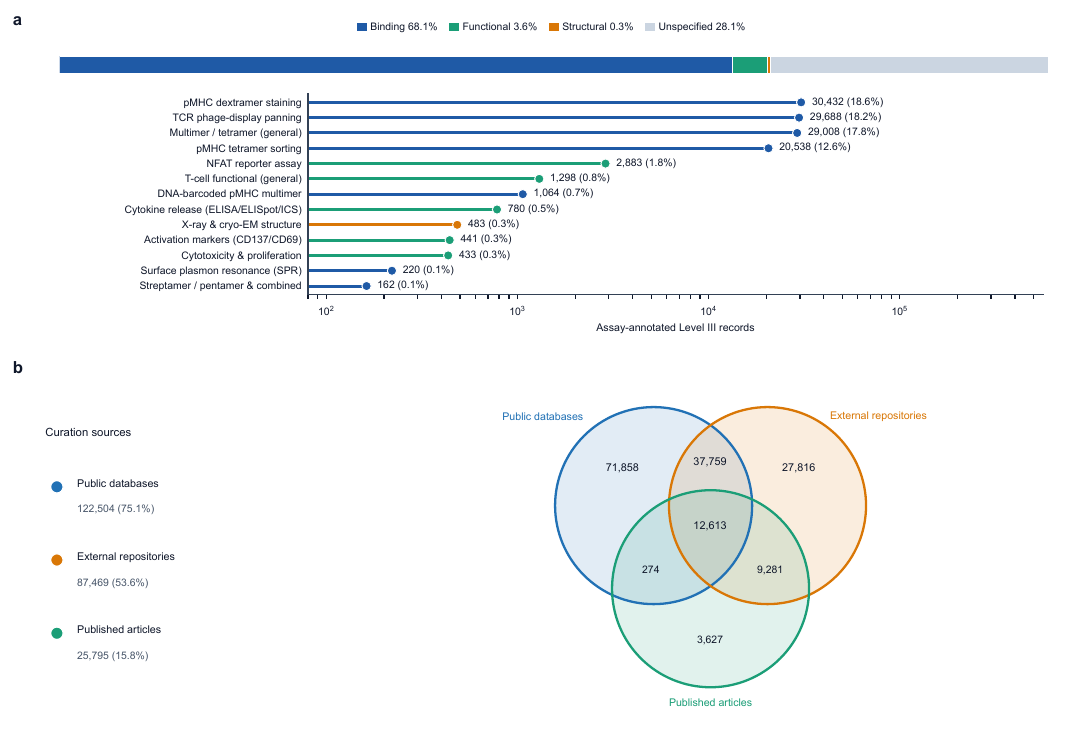}\par}\vspace{6pt}
{\normalfont\sffamily\fontsize{8}{10}\selectfont\noindent\textbf{Extended Data Fig. 1 | Experimental assay composition and curation sources in TPH26.} \textbf{a}, Mutually exclusive experimental assay composition across $n = 163{,}228$ Level~III positive binding records, partitioned into broad assay classes in the upper bar and individual wet-lab techniques across the $117{,}430$ assay-annotated records on a logarithmic scale below, with percentages relative to all Level~III records. \textbf{b}, Overlap of the Level~III records across public databases, external repositories and published articles combining main text, figures and supplementary files. Records exclusive to external repositories were traced through data-availability links in curated articles and published benchmark studies.\par}
\end{minipage}\clearpage

\noindent
\begin{minipage}{\textwidth}
{\centering\includegraphics[width=\textwidth,height=0.76\textheight,keepaspectratio]{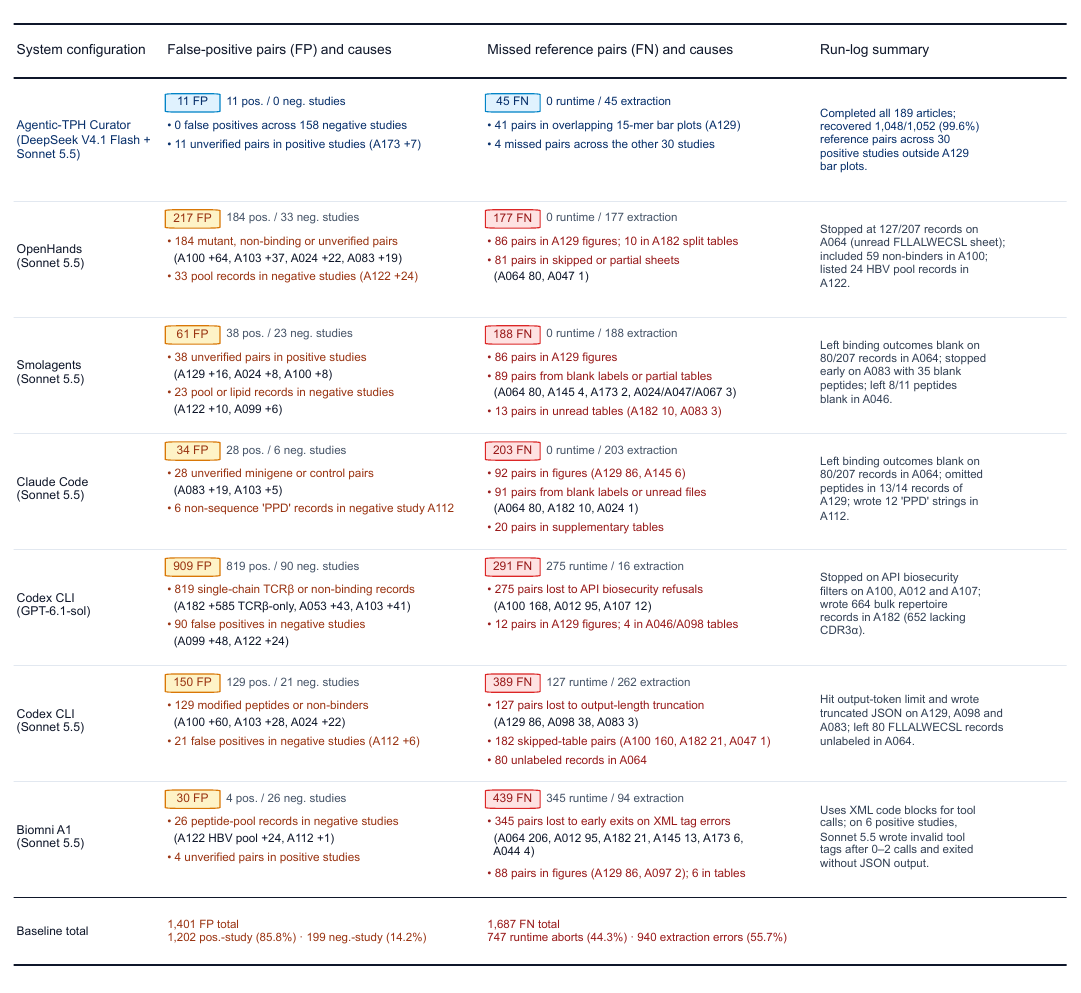}\par}\vspace{6pt}
{\normalfont\sffamily\fontsize{8}{10}\selectfont\noindent\textbf{Extended Data Table 1 | False-positive and false-negative causes on the literature curation benchmark.} Error breakdown across $n = 189$ April--June 2026 benchmark articles ($31$ positive studies with $1{,}138$ reference pairs and $158$ negative studies; Fig.~2d), compiled from per-article outputs and run logs. Shaded badges report total false-positive (FP) and missed reference (FN) pair counts per system alongside subtotals across positive versus negative studies for FP and runtime interruptions versus extraction errors for FN, with totals across all six baseline runs in the bottom row. Benchmark studies are indexed \texttt{A001}--\texttt{A189} with corresponding DOIs in Source Data; \texttt{+} denotes false-positive pair counts and unsigned numbers denote missed reference pairs.\par}
\end{minipage}\clearpage

\noindent
\begin{minipage}{\textwidth}
{\centering\includegraphics[width=\textwidth,height=0.80\textheight,keepaspectratio]{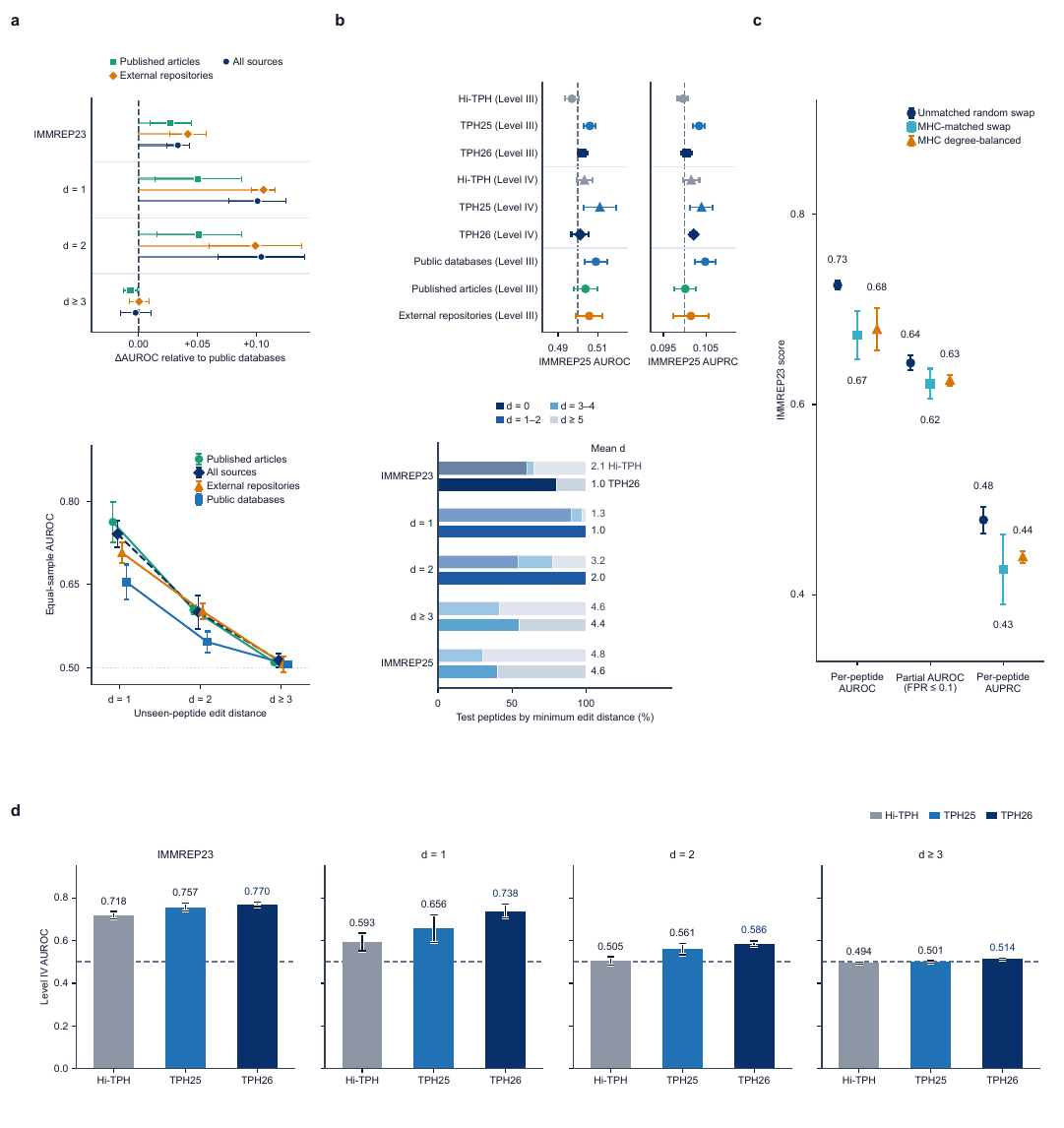}\par}\vspace{6pt}
{\normalfont\sffamily\fontsize{8}{10}\selectfont\noindent\textbf{Extended Data Fig. 2 | Multi-source ablations, IMMREP25 zero-shot boundary, negative-sampling controls and full-TCR Level~IV scaling.} \textbf{a}, Level~III data-source ablations within TPH26 human HLA class I under within-MHC 1:1 degree-balanced negative pairing across predictors trained on $106{,}005$ public-database, $70{,}577$ external-repository or $15{,}742$ published-article pairs. Top: native-scale $\Delta\text{AUROC}$ relative to public databases across IMMREP23 and unseen-peptide sets $d = 1$, $d = 2$ and $d \ge 3$ ($n = 3{,}484$, $1{,}556$, $874$ and $1{,}402$ test pairs); the vertical dashed line marks $0.00$. Bottom: equal-sample AUROC at $n = 15{,}742$ training pairs per source; the horizontal dotted line marks $0.50$. \textbf{b}, External IMMREP25 evaluation across $n = 10{,}000$ observations ($1{,}000$ positives and $9{,}000$ negatives across 20 unseen epitopes) above, with vertical dashed lines marking random performance at $0.50$ and $0.10$. Below: minimum Levenshtein edit-distance distributions to Hi-TPH (upper bars) versus TPH26 (lower bars) training peptides across $n = 20$, $151$, $159$, $281$ and $20$ unique positive test peptides in IMMREP23, $d = 1$, $d = 2$, $d \ge 3$ and IMMREP25, respectively. \textbf{c}, Sensitivity of IMMREP23 metrics to random swap, MHC-matched swap and MHC degree-balanced negative sampling during training. \textbf{d}, Full-TCR Level~IV AUROC across chronological releases on IMMREP23 and unseen-peptide sets $d = 1$, $d = 2$ and $d \ge 3$ ($n = 3{,}484$, $506$, $470$ and $2{,}214$ test pairs); horizontal dashed lines mark $0.50$. Points, bars and error bars in \textbf{a}, the upper panel of \textbf{b}, \textbf{c} and \textbf{d} show mean $\pm$ s.d.\ across $n = 3$ training seeds, using propagated quadrature s.d.\ for $\Delta\text{AUROC}$.\par}
\end{minipage}\clearpage

\noindent
\begin{minipage}{\textwidth}
{\centering\includegraphics[width=\textwidth,height=0.76\textheight,keepaspectratio]{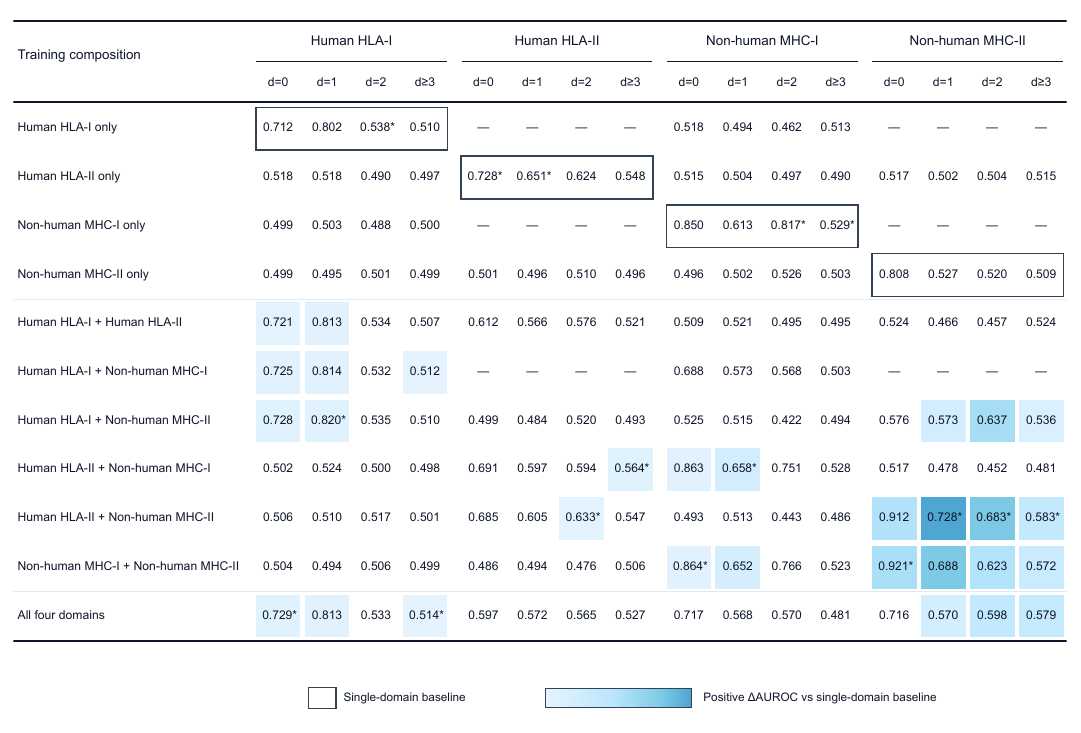}\par}\vspace{6pt}
{\normalfont\sffamily\fontsize{8}{10}\selectfont\noindent\textbf{Extended Data Table 2 | Cross-domain MHC transfer AUROC across single- and multi-domain training compositions.} Mean AUROC across $n = 3$ training seeds for single-domain, pairwise and four-domain Level~III predictors evaluated across all four MHC domains on seen-peptide ($d = 0$) and unseen-peptide ($d = 1$, $d = 2$ and $d \ge 3$) test sets under within-MHC 1:1 degree-balanced negative pairing (test-set sample sizes as in Fig.~4a). Black borders mark single-domain baselines, blue shading indicates positive $\Delta\text{AUROC}$ gains up to $+0.20$ over the corresponding single-domain baseline for joint compositions containing the target domain, asterisks mark the highest mean AUROC per column, and dashes indicate MHC class II test sets omitted for single-domain and pairwise class I predictors bounded by the 13-residue peptide window.\par}
\end{minipage}\clearpage

\noindent
\begin{minipage}{\textwidth}
{\centering\includegraphics[width=\textwidth,height=0.74\textheight,keepaspectratio]{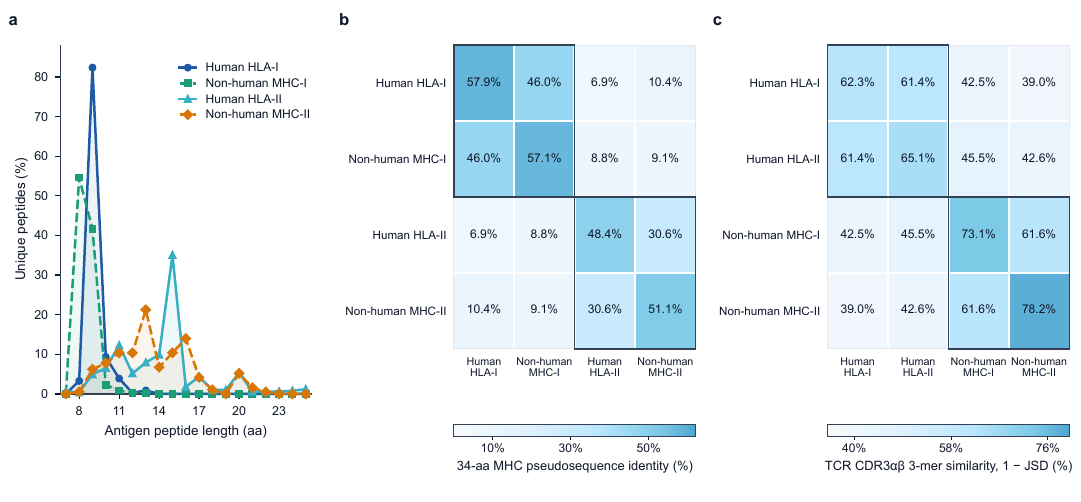}\par}\vspace{6pt}
{\normalfont\sffamily\fontsize{8}{10}\selectfont\noindent\textbf{Extended Data Fig. 3 | Antigen peptide-length distributions, MHC input pseudosequence identity and TCR CDR3$\alpha\beta$ sequence similarity.} \textbf{a}, Length distributions across $n = 3{,}661$ unique Level~III peptides stratified by MHC domain ($n = 2{,}630$ human HLA class I, $346$ non-human MHC class I, $505$ human HLA class II and $193$ non-human MHC class II peptides, with median lengths of 9, 8, 15 and 13 residues, respectively). \textbf{b}, Mean pairwise positional amino-acid identity across 34-residue NetMHCpan~4.1 (single-chain $\alpha_1\alpha_2$) and NetMHCIIpan~4.0 (concatenated $15\,\alpha_1 + 19\,\beta_1$) input pseudosequences for $n = 283$ Level~III MHC alleles ($131$ human HLA class I, $7$ non-human MHC class I, $138$ human HLA class II and $7$ non-human MHC class II alleles), excluding self-pairs along the diagonal; framed diagonal blocks compare structurally homologous pocket positions within each MHC class, whereas off-diagonal blocks reflect positional overlap between class I and class II input encodings. \textbf{c}, Chain-specific CDR3$\alpha\beta$ 3-mer distribution similarity ($1 - \text{JSD}$, \%) across IMGT 105--117 core loops for $n = 139{,}105$ paired Level~III $\alpha\beta$ TCRs grouped by host species ($119{,}299$ human HLA class I, $8{,}701$ human HLA class II, $7{,}035$ non-human MHC class I and $4{,}112$ non-human MHC class II clonotypes; equal-size subsampling of $n = 130$ unique epitope-capped clonotypes per set across $200$ resamples, with disjoint clonotype sets along the diagonal).\par}
\end{minipage}\clearpage

\noindent
\begin{minipage}{\textwidth}
{\centering\includegraphics[width=\textwidth,height=0.78\textheight,keepaspectratio]{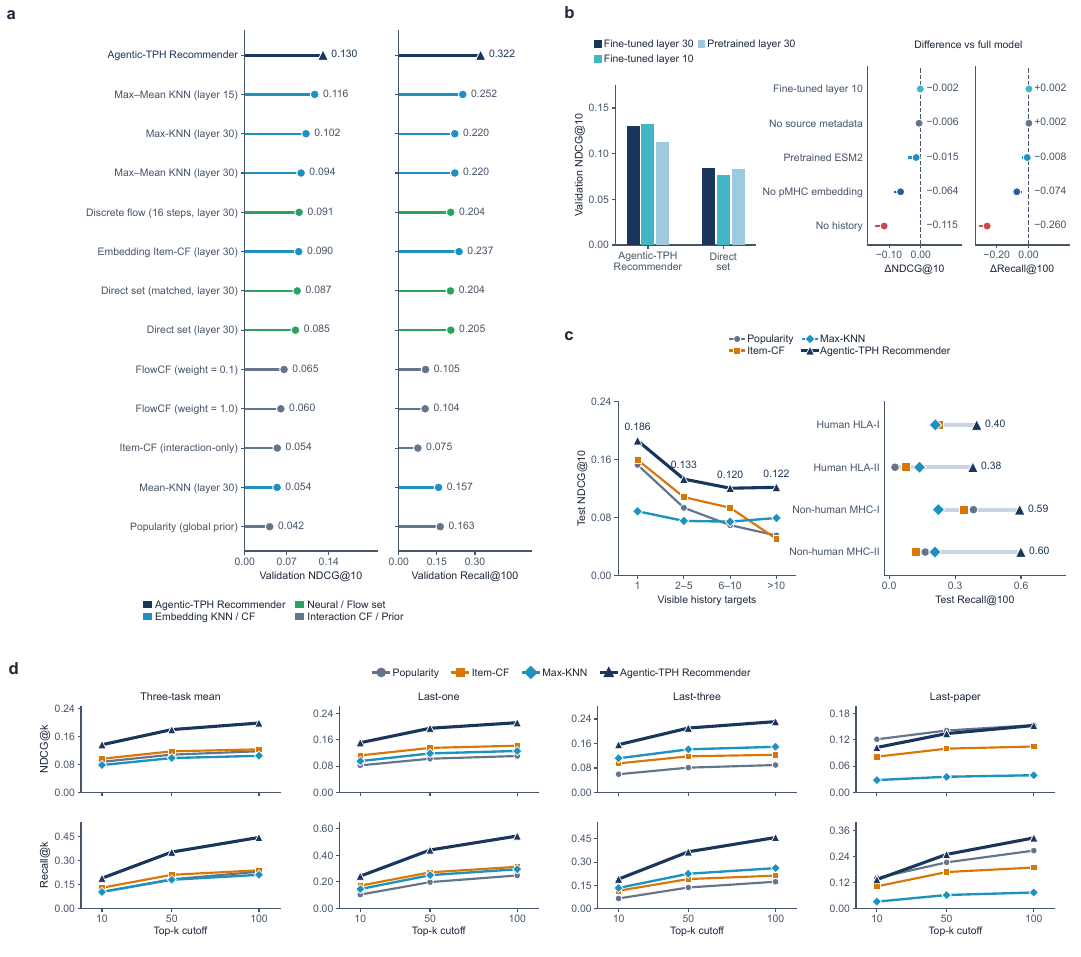}\par}\vspace{6pt}
{\normalfont\sffamily\fontsize{8}{10}\selectfont\noindent\textbf{Extended Data Fig. 4 | Recommendation model selection, component ablations and stratified test performance.} \textbf{a}, Validation ranking accuracy across $n = 1{,}451$ queries in $139$ disjoint coauthor groups over $21{,}051$ candidate pMHCs, comparing Agentic-TPH Recommender with 12 baselines. \textbf{b}, Validation comparison across pMHC encoder layers and pretraining states at left, alongside test ablations relative to the full Agentic-TPH Recommender at right, where removing source metadata omits antigen and disease annotations; error bars show two-sided 95\% cluster-bootstrap confidence intervals across $n = 15{,}367$ test queries in $417$ disjoint coauthor groups from $1{,}000$ resamples. \textbf{c}, Equal-weight three-task test $\text{NDCG}@10$ stratified by visible researcher history length ($n = 2{,}649$, $4{,}926$, $2{,}901$ and $4{,}891$ queries across $1$, $2$--$5$, $6$--$10$ and $>10$ prior targets) at left and $\text{Recall}@100$ stratified by target MHC domain ($n = 11{,}403$, $1{,}101$, $3{,}002$ and $449$ queries) at right. \textbf{d}, Test $\text{NDCG}@k$ and $\text{Recall}@k$ across top-$k$ cutoffs for the equal-weight three-task mean ($n = 15{,}367$ queries) and the \textit{Last-one} ($n = 7{,}110$), \textit{Last-three} ($n = 6{,}237$) and \textit{Last-paper} ($n = 2{,}020$) tasks. Point estimates for learned models show means across $n = 3$ random seeds.\par}
\end{minipage}\clearpage

\noindent
\begin{minipage}{\textwidth}
{\centering\includegraphics[width=\textwidth,height=0.78\textheight,keepaspectratio]{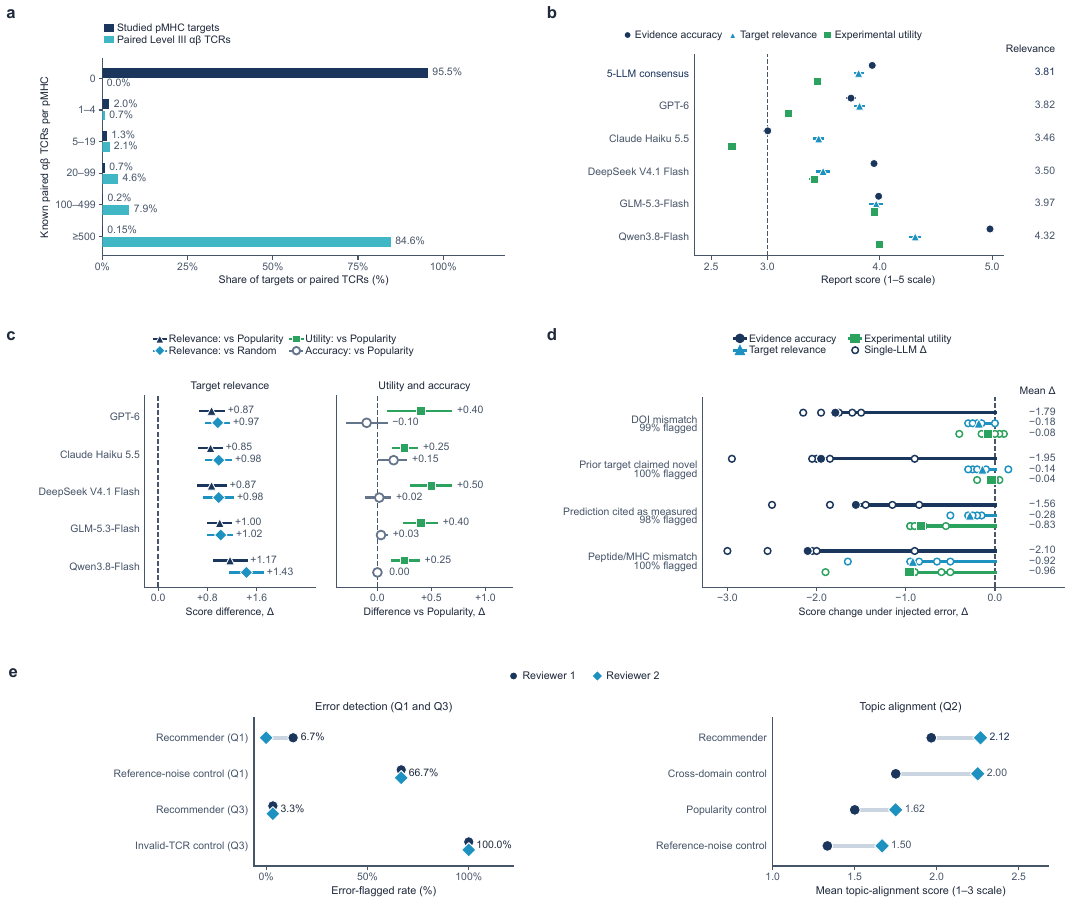}\par}\vspace{6pt}
{\normalfont\sffamily\fontsize{8}{10}\selectfont\noindent\textbf{Extended Data Fig. 5 | Paired-TCR scarcity, multi-LLM report evaluations and per-reviewer human evaluation.} \textbf{a}, Distribution of known paired Level~III $\alpha\beta$ TCRs across $n = 21{,}051$ researcher-profiled pMHC targets alongside each bin's share of $n = 133{,}267$ profile-linked Level~III TCR records. \textbf{b}, Blinded single-recipient evaluation of $n = 798$ personalized reports across five LLM judge families on evidence accuracy, target relevance and experimental utility; points and error bars show means and two-sided 95\% normal-approximation confidence intervals, the vertical dashed line marks $3.0$ and numbers at right state mean target relevance. \textbf{c}, Paired recommendation-content controls across $n = 60$ stratified researchers comparing Agentic-TPH Recommender reports with Popularity and Random controls across the five LLM families, showing paired mean differences $\Delta$ and two-sided 95\% bootstrap confidence intervals from $2{,}000$ resamples. \textbf{d}, Paired negative controls across $n = 80$ reports injected with single factual errors ($20$ reports per error class evaluated by all five LLM families); solid markers and right-hand numbers show five-LLM mean score changes $\Delta$, open circles show single-LLM $\Delta$ values and y-axis labels report mean error-flagging rates. \textbf{e}, Per-reviewer breakdown of the double-blind human evaluation across $n = 45$ masked reports rated per reviewer, showing Q1 literature-mismatch and Q3 invalid-TCR flagging rates at left ($30$ Recommender, $3$ reference-noise and $4$ invalid-TCR reports per reviewer) and mean Q2 topic-alignment scores at right ($30$ Recommender, $4$ cross-domain, $4$ popularity and $3$ reference-noise reports per reviewer), with two-reviewer means next to each row.\par}
\end{minipage}

\end{document}